%% file: main.tex
\documentclass[10pt,twocolumn,letterpaper]{article}
\usepackage[pagenumbers]{cvpr}
\input{preamble}


\definecolor{cvprblue}{rgb}{0.21,0.49,0.74}
\usepackage[pagebackref,breaklinks,colorlinks,allcolors=cvprblue]{hyperref}
\usepackage{orcidlink,fancyhdr}
\def\confName{CVPR}
\def\confYear{2027}
\title{ThermoWeaver: Thermal Data Policies for Task-Valid Manipulation Data}
\author{{\normalsize Biwen Yang\,\orcidlink{0009-0009-7887-7906}\quad Zonglu Hu\quad Zhehao Zhang\quad Kaizheng Chen\quad Ruiheng Zhang\,\orcidlink{0000-0002-5460-7196}\textsuperscript{*}}\\[5pt]{\normalsize Beijing Institute of Technology, Beijing, China}\\[3pt]{\footnotesize $^{*}$Corresponding author}}
\hypersetup{pdftitle={ThermoWeaver: Thermal Data Policies for Task-Valid Manipulation Data},pdfauthor={Biwen Yang, Zonglu Hu, Zhehao Zhang, Kaizheng Chen, Ruiheng Zhang},pdfsubject={Thermal manipulation data, executable verification, behavior revision},pdfkeywords={robotics, thermal simulation, multimodal agents, data generation}}
\makeatletter
\def\@maketitle{%
  \newpage\null\vskip 8pt
  \begin{center}
    {\Large\bfseries\@title\par}
    \vskip 12pt
    {\normalsize\lineskip .5em\begin{tabular}[t]{c}\@author\end{tabular}\par}
    \vskip 8pt
  \end{center}}
\makeatother

\begin{document}
\maketitle
\thispagestyle{fancy}
\raggedbottom
\setlength{\textfloatsep}{8pt plus 2pt minus 2pt}
\setlength{\intextsep}{8pt plus 2pt minus 2pt}
\setlength{\floatsep}{8pt plus 2pt minus 2pt}
\setlength{\dbltextfloatsep}{10pt plus 2pt minus 2pt}
\setlength{\dblfloatsep}{8pt plus 2pt minus 2pt}
\input{sections/paper}

{\small
\bibliographystyle{ieeenat_fullname}
\bibliography{references}
}
\end{document}

%% file: preamble.tex
\usepackage{array,multirow,colortbl,tabularx}
\usepackage{placeins}
\usepackage{iftex}
\ifPDFTeX\usepackage[accsupp]{axessibility}\fi
\usepackage{tikz}
\usetikzlibrary{arrows.meta,positioning,fit}

\newcommand{\method}{\textsc{ThermoWeaver}}


%% file: sections/paper.tex
\begin{abstract}
A robot can carry an object to its destination even as the surface under its
fingers warms past the task limit. To turn such executions into useful
training demonstrations, we must check the contact history and change the
behavior when it fails. We present \method{}, an agent framework that
produces task-valid RGB--thermal--action demonstrations from dynamic thermal
simulation. A general-purpose multimodal large language model (MLLM) builds
executable checks from the task requirements. These checks locate violations
in the recorded contacts and temperatures, giving the agent evidence to revise
the grasp or action timing. Each revision starts from the original thermal
conditions and is checked against the same task before entering the dataset.
On the same twelve requests across four MLLM backbones without thermal-task
fine-tuning, \method{} delivers valid demonstrations in 24 of 48 trials,
compared with 13 for direct tool use. It retains more valid sources and doubles successful revisions
from 6 to 12. Verification guides both demonstration selection and the production of
valid alternatives.

\end{abstract}

\section{Introduction}

\begin{figure*}[!tp]
\centering
\includegraphics[width=\textwidth]{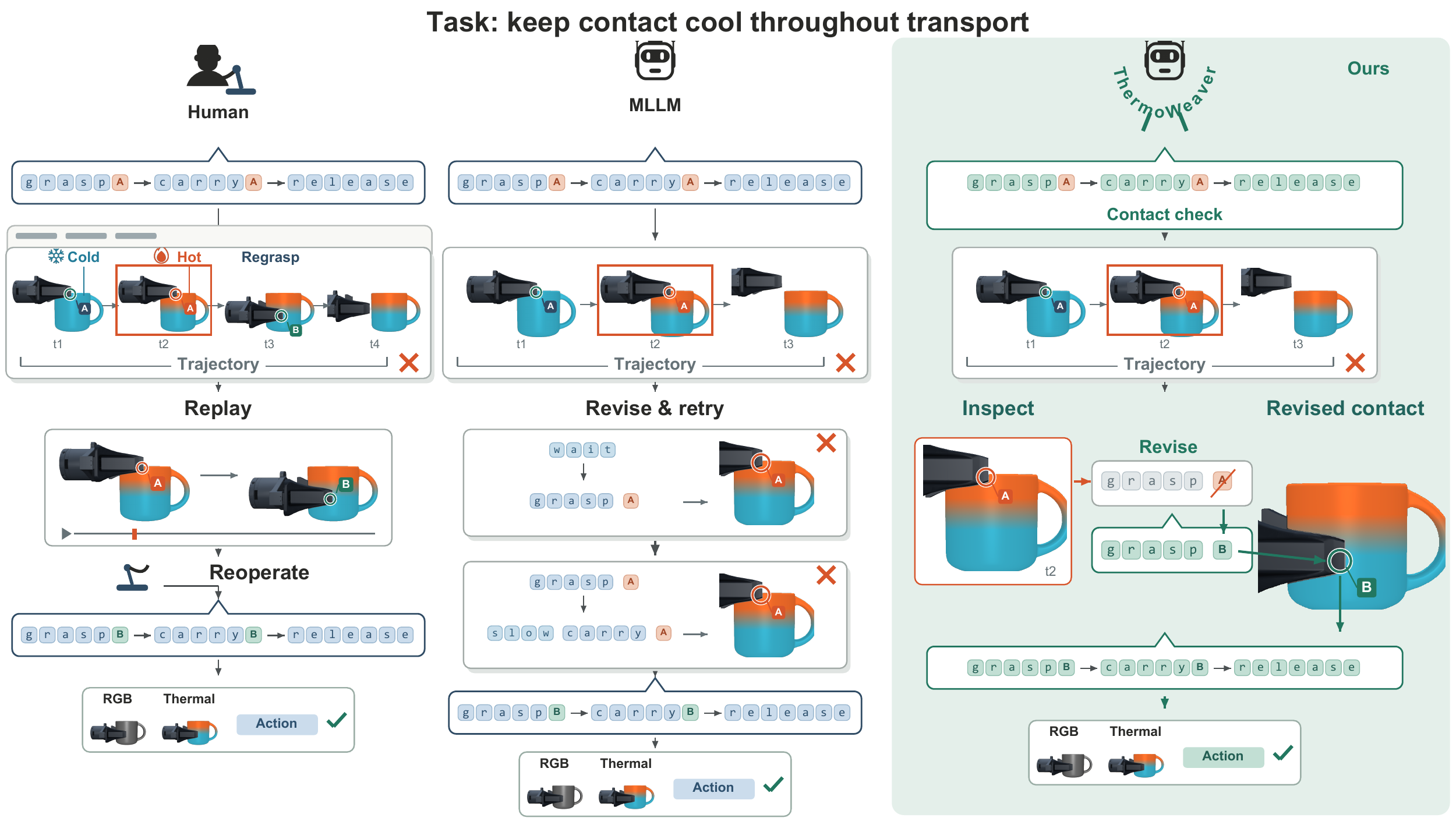}
\caption{\textbf{From action proposals to verified thermal demonstrations.}
The illustrative manual workflow and direct-MLLM route contrast repeated replay and timing edits with ThermoWeaver's contact checks and evidence-guided revision. A localized thermal violation links the failing contact at A to a revised grasp at B; the revised action is executed and verified to produce an RGB--thermal--action record.}
\label{fig:overview}
\end{figure*}

Training robots to act on temperature requires demonstrations that connect
thermal observations to contact choices and action timing.
RGBT--action data supports this capability~\cite{su2026hearth,yu2026safe},
and thermal assets and rendering make simulation a promising source of
such data~\cite{su2026hearth,pedro2021thrend}. Dynamic thermal simulation
allows temperature to evolve as the robot acts. An object can warm while
it is held, so the validity of a grasp can change during a single execution.
Producing demonstrations from these interactions requires checking what
happened throughout the task.

For example, a sustained cold-contact task requires the robot to complete
the motion, maintain contact, and keep the contact temperature at or below
the limit throughout transport. In Fig.~\ref{fig:verified-grasp-repair},
contact initially satisfies the limit, but ambient heating causes a
violation later in transport. The motion succeeds mechanically, yet the
trajectory cannot serve as a valid demonstration. Removing a pre-grasp
wait and changing the grasp location yields a valid execution from the
same initial conditions.

This example shows why checking and revision belong in the same production
loop. A check tells us which executions to keep. Its evidence also identifies
where and when a failed interaction needs to change. The task requirement
then provides a common criterion for evaluating the revised action.
Instead of discarding every failed source, the producer can use its contact
and temperature history to construct a valid alternative that meets the task.

General-purpose MLLMs can compose control and perception
calls~\cite{liang2023code,zook2025grs}, revise programs using execution
feedback~\cite{wang2023voyager,ma2024eureka,liu2025hycodepolicy}, and construct
simulation demonstrations~\cite{wang2024gensim,wang2023robogen}.
We build on these capabilities with \method{}. Its \emph{thermal data policy}
uses the same task requirements to check executions, guide behavior revision,
and decide which demonstrations enter the dataset. The agent builds a check
by composing queries over recorded contacts, temperatures, and task events.
The check returns a verdict and the contact and time associated with any
violation. A passing source proceeds to review and synchronization. When
revision is needed, the agent uses this evidence to change the grasp or action
timing, then re-executes and checks the new action from the same initial
thermal state.

To propose a correction, the agent also needs to see the manipulation context.
ThermoScope selects task-relevant moments for it to inspect first. A candidate
ranker then uses mechanical previews to prioritize the proposed revisions
under the available execution budget. These two lightweight models organize
observation and execution within the verification--revision loop.

Across four MLLM backbones, \method{} increases verified deliveries from
13/48 to 24/48 under the same replacement-execution budget. The gains come
from both retaining more valid sources and doubling verified replacements
from 6 to 12. Composing task checks also reduces mean authoring time from
92.8 to 27.9 seconds. Controlled studies examine how these checks, selected
views, and candidate ordering support behavior revision.

Our contributions are:
\begin{itemize}
\item A thermal data policy that uses the same task requirements to verify
source executions, guide behavior revision, and admit demonstrations.
\item Executable task checks that resolve requirements against realized
contacts and event intervals and return localized evidence for targeted behavior revision.
\item A production framework with lightweight observation and action
selectors, evaluated across four frozen MLLMs and in controlled component
studies. It improves both valid source retention and revision yield.
\end{itemize}

\begin{figure*}[!t]
\centering
\includegraphics[width=\textwidth]{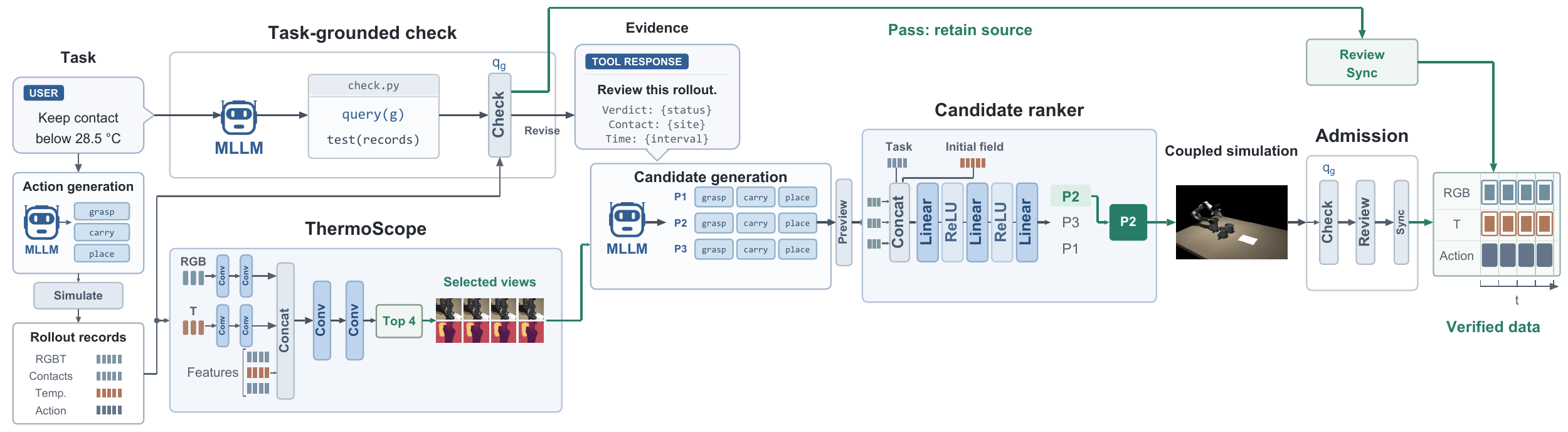}
\caption{\textbf{ThermoWeaver's generation, verification, and revision pipeline.}
The upper branch retains a passing source after review and synchronization.
The revision branch combines checker evidence with ThermoScope-selected views
to guide new action proposals. Ranking selects a candidate for coupled
simulation, followed by the same task check, review, and synchronization.
Both paths produce synchronized RGBT--action demonstrations that satisfy the original task requirements.}
\label{fig:architecture}
\end{figure*}

\section{Related Work}
\paragraph{Thermal robot learning and simulation.}
HEARTH associates measured thermal properties with object geometry and
provides simulation demonstrations for temperature-aware
manipulation~\cite{su2026hearth}. Safe-Night VLA integrates thermal perception
into robot manipulation~\cite{yu2026safe}. ThRend provides
infrared rendering from specified thermal conditions~\cite{pedro2021thrend}.
Conditional infrared synthesis also controls thermal appearance from scene
cues~\cite{mayr2024narrowing}.
Dynamic simulation supplies evolving temperature fields. We study how task
requirements turn its executions into demonstrations through verification
and behavior revision.

\paragraph{Automated manipulation data generation.}
MimicGen adapts source demonstrations to varied manipulation
settings~\cite{mandlekar2023mimicgen}. GenSim generates simulation task programs
and demonstrations~\cite{wang2024gensim}, while RoboGen organizes task and scene
generation with supervision and behavior acquisition~\cite{wang2023robogen}.
GRS generates simulation tasks and tests from real-world images~\cite{zook2025grs}.
These methods automate the construction of tasks and demonstrations.
For temperature-dependent tasks, the executed contact history determines
whether a demonstration is valid. We use that history both to decide
which trajectories to retain and to guide revisions of failed executions under the original task requirements. 

Simulation suites and procedural scene tools expand task and environment
variation~\cite{zhu2020robosuite,9001253,gu2023maniskill2,liu2023libero,nasiriany2024robocasa,fremont2023scenic,elmaaroufi2024scenicnl,zhang2024chatscene,hu2024scenecraft,kar2019meta,gao2025genmanip}.
Large robot datasets support generalist visuomotor learning across these
variations~\cite{walke2023bridgedata,o2024open,khazatsky2024droid,brohan2022rt,brohan2023rt,team2024octo,kim2024openvla,chi2025diffusion}.
Our focus is demonstration validity in a dynamic thermal environment:
each retained or revised trajectory must satisfy its instruction throughout
the realized interaction.

\paragraph{Executable agents and execution monitoring.}
Code as Policies composes perception and control APIs into executable
programs~\cite{liang2023code}. Voyager improves programs through execution
feedback and accumulates reusable skills~\cite{wang2023voyager}; Eureka revises
reward code using training feedback~\cite{ma2024eureka}. HyCodePolicy combines
code generation, VLM monitoring at execution checkpoints, and program
repair~\cite{liu2025hycodepolicy}. ThermoWeaver uses execution feedback to revise the physical interaction:
the MLLM changes contact or timing, and a new execution must satisfy the
original instruction before it becomes a reusable manipulation demonstration.

Robot planners ground language in skills, programmatic action spaces, or
spatial objectives~\cite{ahn2022can,singh2022progprompt,huang2023voxposer}. Multimodal models
also condition actions on visual and language prompts~\cite{jiang2023vima,driess2023palm}.
Interactive agents use observations and feedback to update their
decisions~\cite{huang2022inner,yao2022react,shinn2023reflexion}. Executable thermal checks draw
on the broader idea of specifying program behavior through constraints
and queries over recorded execution states~\cite{solar2006combinatorial,jha2017theory}.

\paragraph{Task-conditioned localization.}
Moment-DETR localizes query-relevant temporal moments and predicts saliency
from video and language representations~\cite{lei2021detecting}. Segment Anything provides promptable spatial masks~\cite{kirillov2023segment}. RoboPoint
predicts image-space affordance points conditioned on language
instructions~\cite{yuan2024robopoint}. These works use task context to identify relevant moments or locations.
ThermoScope applies this idea to inspection during data production: it uses
thermal observations, interaction signals, and task requirements to select
frames for an MLLM. The selected views provide visual context for interpreting
checker evidence and proposing a revised action.

\section{ThermoWeaver}

\subsection{Overview and problem formulation}
\label{sec:overview}
Figure~\ref{fig:architecture} shows two paths from execution to data:
a passing source follows the upper branch to retention; a source needing
revision follows the proposal, ranking, and re-execution path. Both begin
with a source trajectory generated in the dynamic simulator. The MLLM builds a task
check and reviews its evidence alongside selected observations. A passing
source proceeds to review, synchronization, and admission. For a failed source, the
MLLM proposes revised actions, the ranker orders them, and the simulator
executes a replacement. The same check evaluates the new trajectory.
Inconclusive evidence can prompt more queries or revision.

Formally, the request specifies a task $g=(\ell,\kappa)$ with instruction
$\ell$ and numerical requirements $\kappa$, a scene $s$, an initial thermal
condition $\phi$, and the record of source program $p_0$. For the source
($i=0$) and any replacement ($i=1$),
\begin{equation}
 \tau_i=\mathcal F(s,\phi,p_i),\qquad
 v_i=q_g(\tau_i;\mathcal I).
 \label{eq:backend}
\end{equation}
The simulator $\mathcal F$ supplies the trajectory and its aligned physical
records $\tau_i$. Its interface $\mathcal I$ exposes controls and queries over
entities, contacts, temperatures, and events. The agent uses these queries
to implement $q_g$, which returns a verdict and its supporting evidence.

The MLLM expresses the task as requirements
$\Gamma_g=\{\gamma_j\}_{j=1}^{m}$. Each requirement binds an entity or role
to a spatial support, an event or interval, and a predicate. The set covers
mechanical completion, required contact, and thermal conditions, with the
thresholds supplied by the task.

\subsection{Executable physical verification}
\label{sec:assessment}
\paragraph{Check construction.}
Consider the sustained cold-contact task in B38. The checker first finds
the lift and transport-end events. It then retrieves the finger contacts
between them and compares their temperatures with the 28.5$^\circ$C limit.
A violation returns the failing contact and time; insufficient evidence
returns unknown. These operations turn the task requirement into an
executable check:
\begin{equation}
 q_g=\operatorname{Compose}(\Gamma_g;\mathcal I,\mathcal L),
 \label{eq:program}
\end{equation}
where $\mathcal L$ contains the supplied query and analysis operators.
The agent selects a compatible checker or composes a new workflow from
these operators.

The checker refers to events and contact roles rather than fixed timestamps
or grasp sites. After a revision, it resolves the same selectors against the
new record. Moving the grasp or changing the lift time therefore changes
the measurements it examines while preserving the task requirement.
Changing the task can instead change the required interval or predicate
(Fig.~\ref{fig:window-effect}). The runtime reuses identical measurements
across compatible checks on the same record.

\paragraph{Execution-grounded assessment.}
In practice, a cold-contact check passes a sample when its recorded
temperature upper bound is at or below the task limit. To satisfy this
requirement throughout an interval, every qualifying contact sample must
comply. The sample with the smallest satisfaction margin therefore
determines the execution margin.
For requirement $\gamma_j$, let $\mathcal C_{g,j}(\tau_i)$ denote its resolved
set of locations and times and $m_{g,j}$ its signed satisfaction
margin, with nonnegative values indicating compliance. For a
condition required throughout a nonempty support, its execution margin is
\begin{equation}
 \rho_{g,j}(\tau_i)=
 \min_{(x,t)\in\mathcal C_{g,j}(\tau_i)}
 m_{g,j}(x,t;\tau_i,\kappa).
 \label{eq:contactmargin}
\end{equation}
In practice, a cold-contact sample passes when its entire recorded
temperature interval is at or below the limit. It fails when the entire
interval is above the limit. An interval that straddles the limit remains
unresolved. Other task predicates use their specified reductions.
Contact presence and continuity form separate task requirements.

The check returns $v_i=(\hat y_i,\boldsymbol\rho_i,w_i)$.
The verdict $\hat y_i$ is fail when evidence establishes a violation, pass
when all requirements are established, and unknown otherwise. A complete
record showing an absent required interaction establishes failure; unavailable
records leave the corresponding requirement unresolved. Mechanical and
thermal requirements share one task specification.

The witness $w_i$ identifies the affected requirement, contact, interval,
and supporting measurements.

\subsection{Guiding inspection and execution}
\label{sec:programs}\label{sec:joint}
The checker identifies the failing contact and time. The MLLM uses images
of the interaction to relate this evidence to the grasp and motion.
ThermoScope selects moments for that inspection; the candidate ranker
then orders the proposed corrections for execution.

\paragraph{ThermoScope.}
At capture time $t$, ThermoScope receives
RGB and thermal target crops $o_t^R,o_t^T$, public interaction features $a_t$,
and visible thermal statistics $b_t$. The simulator supplies entity masks,
phase events, and contact/control records. Separate encoders process the RGB and thermal crops:
\begin{equation}
 h_t=[E_R(o_t^R),E_T(o_t^T),a_t,b_t,e(\Gamma_g)],\quad
 r_{1:T}=H_\theta(h_{1:T}).
 \label{eq:thermoscope}
\end{equation}
Here $e(\Gamma_g)$ encodes the task requirements, and $H_\theta$ scores
the recorded sequence. The top-$K$ scores select moments $\mathcal U_i$ and their
RGB--thermal views for inspection.

Our implementation uses $K=4$, two compact
image encoders, and two temporal convolutional layers, totaling 31,874
parameters. Training targets the first segment with a verified thermal
violation and includes a class for records with no such segment. Labels
come from independent contact measurements. We train on eight executions,
select the checkpoint on two validation executions, and evaluate it on
twelve held-out recordings.

\paragraph{Candidate ranker.}
When revision is needed, the MLLM proposes three legal controller
configurations. A mechanical preview of each yields contact locations,
forces, and timing. A 3,681-parameter MLP pools the preview signals over
time and scores each candidate using the task requirements and initial
temperature field summaries. Ranking prioritizes candidates within the execution budget.
In the production comparison (Sec.~\ref{sec:exp-coverage}), each request
permits one replacement, so only the highest-scoring candidate is executed.

We select the
architecture with five source-family holdouts and train it on twenty labeled
executions.

\subsection{Evidence-guided revision and data admission}
\label{sec:feedback}\label{sec:interventions}\label{sec:expansion}
The checker witness connects a failed requirement to a contact location and
time. The MLLM reads it alongside the source motion and control schedule.
Contact location guides changes to the grasp offset; violation timing guides
changes to the pre-grasp wait or phase durations, within the controller's
legal bounds. In B38, the late transport violation prompts a shorter wait
and a new grasp (Fig.~\ref{fig:verified-grasp-repair}).

The simulator executes the selected action with the original scene, initial
thermal condition, and task requirements. The original $q_g$ resolves the
new contacts and event times and evaluates the resulting history. The MLLM's
review guides further generation and revision. All executed candidates
undergo final physical verification and synchronization; those that satisfy
the task and align the RGB, thermal, and action streams enter the dataset.
Intermediate review decisions are saved for inspection analysis.

\input{sections/experiments}

\FloatBarrier
\section{Conclusion}
ThermoWeaver turns dynamic thermal executions into task-valid demonstrations
by using the same task requirements for verification, behavior revision,
and data admission. Executable checks identify where an interaction fails;
the MLLM uses this evidence to change contact or timing, and the same
check evaluates the new execution. Across four frozen backbones, this loop increases verified
deliveries from 13/48 to 24/48 through both source retention and successful
revision. The key is to make verification part of data production: a failed
interaction provides evidence for the next action, and the task requirement
connects that correction to a valid demonstration.

%% file: sections/experiments.tex
\section{Experiments}
We first ask whether the framework produces more valid demonstrations and
which executions it recovers. We then examine the checks that establish
task validity, the views supplied for inspection, and their role
in revision.

\begin{figure*}[!t]
\centering
\includegraphics[width=\textwidth]{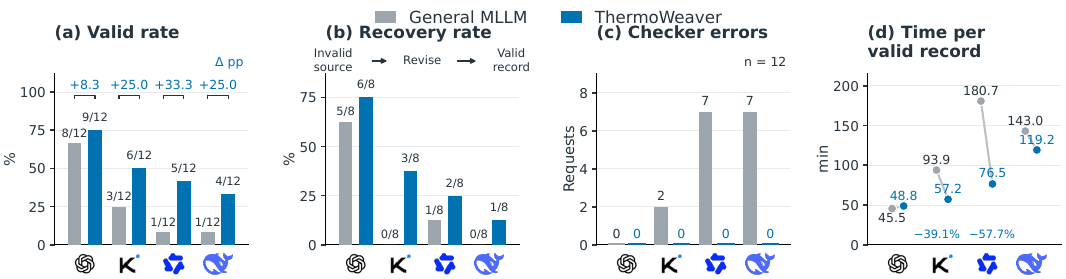}
\caption{\textbf{Production outcomes on the same 12 requests per backbone.} (a) Fraction yielding a valid demonstration, with gains in percentage points. (b) Fraction of eight invalid sources recovered by revision. (c) Requests ending in checker errors after one allowed correction. (d) Total recorded processing minutes per valid delivery, including time spent on unsuccessful requests.}
\label{fig:backbone-metrics}
\end{figure*}

\subsection{Verified data production}
\label{sec:exp-coverage}\label{sec:exp-cost}
\paragraph{Requests and configurations.}
Twelve fixed requests in a common mechanical scene are paired across two
producers and four MLLM backbones, giving 48 production trials per method. The independent reference classifies
three sources as valid, eight as invalid, and one as unresolved. The requests vary
thermal boundary location, ambient heating, waiting time, and their joint
effects under sustained-contact or final-window requirements. Each supplies
an executed source, scene, initial thermal state, numerical requirements,
and legal controls. The cold threshold is 28.5$^\circ$C, the maximum
contiguous contact gap is 20\,ms, and final-window requests use the last
0.75\,s before transport end. Actual contacts and events determine the intervals.

Within each backbone, both producers receive the same source record, physical
query API, legal controls, and inference settings. The general MLLM writes
checking code directly, while TW composes checks and uses ThermoScope for
inspection. Both can correct a checker error once. If a source requires
revision, each producer proposes three candidates under the original task
and initial thermal field. The general MLLM executes its first proposal and
TW executes its highest-ranked proposal. Each receives one replacement
attempt of up to 60,000 steps.

\paragraph{Measures.}
A valid delivery is a retained source or a revised execution confirmed by
the independent reference. After the producer records its admission decision, this separately
implemented evaluator checks the contacts, temperature bounds, and events
against the task. Reference labels are withheld from the producer. False acceptance (FA) counts admitted records
rejected by that reference. Processing time covers the full request, from checker authoring through
simulation and review, including unsuccessful attempts and excluding queue
waiting. Table~\ref{tab:generation} reports recorded minutes per request.

\begin{table}[!htbp]
\centering\footnotesize\setlength{\tabcolsep}{1.5pt}
\caption{\textbf{Verified demonstrations across four MLLM backbones.} Each row covers 12 requests. Revised counts valid deliveries requiring a new execution. FA counts false acceptances. Input is in thousands of tokens. Dashes denote unavailable usage.}
\label{tab:generation}
\begin{tabularx}{\columnwidth}{@{}Xlccccc}\toprule
\textbf{Backbone} & \textbf{Agent} & \textbf{Valid} & \textbf{Revised} & \textbf{FA} & \textbf{Min/req.} & \textbf{Input (k)}\\\midrule
 & General & 8 & 5 & 0 & 30.4 & ---\\
\multirow{-2}{*}{GPT-6.1 Sol} & \cellcolor[gray]{.94}TW & \cellcolor[gray]{.94}\textbf{9} & \cellcolor[gray]{.94}\textbf{6} & \cellcolor[gray]{.94}0 & \cellcolor[gray]{.94}36.6 & \cellcolor[gray]{.94}455.3\\
\addlinespace[2pt]
 & General & 3 & 0 & 0 & 23.5 & ---\\
\multirow{-2}{*}{Kimi K2.8 Preview} & \cellcolor[gray]{.94}TW & \cellcolor[gray]{.94}\textbf{6} & \cellcolor[gray]{.94}\textbf{3} & \cellcolor[gray]{.94}0 & \cellcolor[gray]{.94}28.6 & \cellcolor[gray]{.94}---\\
\addlinespace[2pt]
 & General & 1 & 1 & 0 & 15.1 & 1,058.3\\
\multirow{-2}{*}{Qwen3.8 Flash} & \cellcolor[gray]{.94}TW & \cellcolor[gray]{.94}\textbf{5} & \cellcolor[gray]{.94}\textbf{2} & \cellcolor[gray]{.94}0 & \cellcolor[gray]{.94}31.9 & \cellcolor[gray]{.94}80.7\\
\addlinespace[2pt]
 & General & 1 & 0 & 0 & 11.9 & 145.0\\
\multirow{-2}{*}{DeepSeek Flash} & \cellcolor[gray]{.94}TW & \cellcolor[gray]{.94}\textbf{4} & \cellcolor[gray]{.94}\textbf{1} & \cellcolor[gray]{.94}0 & \cellcolor[gray]{.94}39.7 & \cellcolor[gray]{.94}79.1\\
\bottomrule\end{tabularx}
\end{table}

\paragraph{More valid demonstrations.}
ThermoWeaver produces more valid demonstrations on every backbone
(Table~\ref{tab:generation}, Fig.~\ref{fig:backbone-metrics}a), delivering
\textbf{24/48 valid records compared with 13/48} for direct tool use. Two improvements
contribute to this gain: retaining valid sources increases from 7 to 12,
and producing valid revisions increases from 6 to 12. Both methods record
zero false acceptances. The component ablation in
Sec.~\ref{sec:end-to-end-ablation} follows up on the revision gains by
removing the checks, targeted views, or candidate ranking.

Figure~\ref{fig:backbone-metrics}b shows revision recovery, while panel (c)
shows where requests stop: checker/API or correction errors terminate
\textbf{sixteen general-agent requests and no ThermoWeaver requests}. An unusable
checker ends a request before the agent can retain its source or attempt
a revision. A working checker enables both retention and revision.

TW spends more recorded time per request on every backbone. The higher
yield spreads this cost over more valid demonstrations: time per valid
delivery decreases by 39.1\% for Kimi and 57.7\% for Qwen
(Fig.~\ref{fig:backbone-metrics}d). Checker construction time is measured
separately in Sec.~\ref{sec:exp-checks}.

\begin{figure*}[!t]
\centering
\includegraphics[width=\textwidth]{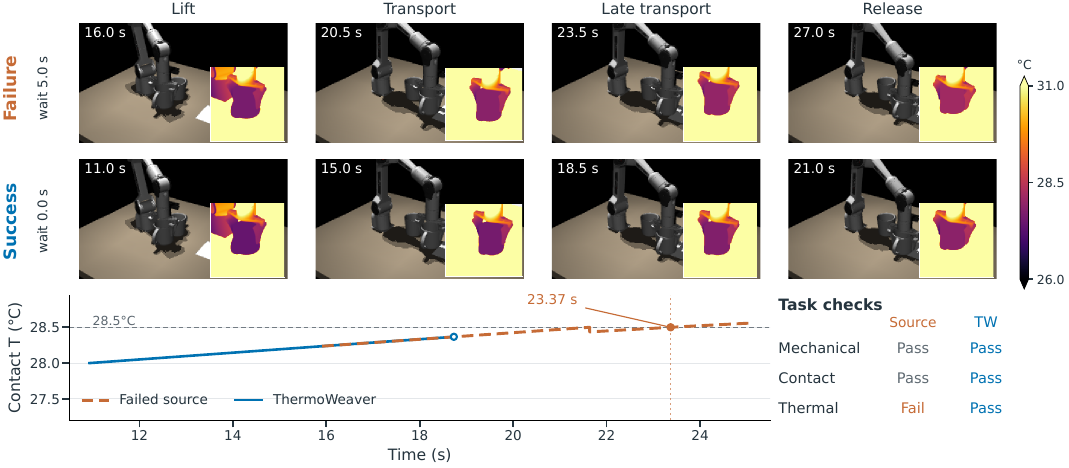}
\caption{\textbf{Thermal failure and recovery during transport.} The source (top) crosses the contact-temperature limit at 23.37\,s. The revision (bottom) stays below it through transport. Columns align motion stages. Insets use a common 26--31$^\circ$C scale. Curves show contact-temperature upper bounds. The filled and open markers indicate the first violation and revised transport end, respectively.}
\label{fig:verified-grasp-repair}
\end{figure*}

\begin{figure}[!htbp]
\centering
\includegraphics[width=\columnwidth]{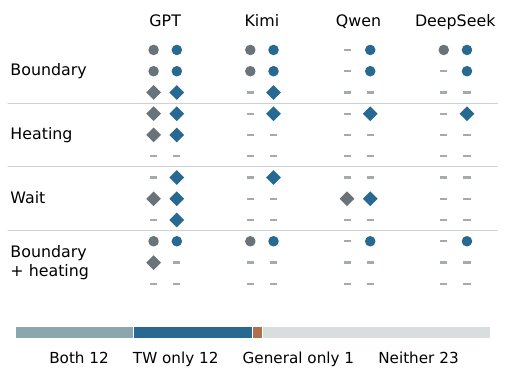}
\caption{\textbf{Paired deliveries by request.} Each row is one thermal
condition within its group. Within each cell, the general
agent is on the left and TW on the right. A circle denotes a retained source,
a diamond a verified revision, and a dash no delivery.}
\label{fig:request-pairs}
\end{figure}

\paragraph{Recovering failures under heating and waiting.}
Revision gains are concentrated in the ambient-heating and pre-grasp-wait
groups (Fig.~\ref{fig:request-pairs}). All six sources in these groups fail
their tasks. Across four backbones, ThermoWeaver recovers 10 of the 24
trials, compared with 4 for direct tool use. TW also delivers on two
pre-grasp-wait conditions that the general agent never solves.

The joint boundary--heating group shows a different pattern: all four TW
deliveries retain a valid source, while the direct agent retains two and
revises one. The direct agent alone delivers on one condition in this group.
Thus the additional data comes from both recognizing usable sources and
constructing valid replacements.

\paragraph{A revision under ambient heating.}
Figure~\ref{fig:verified-grasp-repair} shows the B38 production request with
GPT-6.1 Sol at low effort. An object initialized at 27.2$^\circ$C is manipulated
in a 38$^\circ$C environment. The source initially establishes compliant
transport contact, with a verified temperature upper bound of
28.235$^\circ$C at lift. As the thermal state evolves, the first confirmed
violation of the 28.5$^\circ$C limit occurs at 23.370\,s, while mechanical completion and bilateral
continuity pass.

The MLLM-generated revision removes a 5\,s wait and changes the body-local
contact offset from 10 to 14\,mm. Its contact-temperature upper bound stays at or below
28.367$^\circ$C throughout transport, and independent verification
confirms the delivered trajectory. The task, initial thermal field, and
mechanical goal remain fixed.

\paragraph{Which behaviors do the revisions produce?}
Across the twelve verified TW replacements, eight programs change the
body-local contact offset and ten change the pre-grasp wait; seven change
both. The B38 request provides a within-condition comparison: all four
backbones start from the same failed program and produce a verified
replacement (Table~\ref{tab:b38-controls}). GPT and Kimi move the target
contact in opposite directions along the object's local axis. Qwen keeps
the original offset and shortens the wait from five seconds to one.
The DeepSeek program retains those two settings and uses a shorter release
phase. These verified programs satisfy the same requirement through different
controller settings. The task defines which interactions are acceptable
while allowing several ways to realize them.

\begin{table}[!htbp]
\centering\small\setlength{\tabcolsep}{4pt}
\caption{\textbf{Different verified actions for the same heated object.}
Selected controller settings for B38. Offset is the commanded body-local
$z$ offset. Release is the programmed phase duration.}
\label{tab:b38-controls}
\begin{tabularx}{\columnwidth}{@{}Xrrr@{}}\toprule
\textbf{Program} & \textbf{Offset (mm)} & \textbf{Wait (s)} & \textbf{Release (s)}\\\midrule
Failed source & 10 & 5.0 & 5.0\\\midrule
GPT & 14 & 0.0 & 6.0\\
Kimi & 8 & 0.5 & 3.5\\
Qwen & 10 & 1.0 & 5.0\\
DeepSeek & 10 & 5.0 & 3.0\\\bottomrule
\end{tabularx}
\end{table}

\subsection{Executable task checks}
\label{sec:exp-checks}
The production loop needs a check that follows the task even when the
action or required interval changes. We first test this task dependence,
then examine incomplete records and the effort needed to construct checks.

\begin{table}[!htbp]
\centering\small\setlength{\tabcolsep}{3pt}
\caption{\textbf{Free-form and composed task checks.} GPT-6.1 Sol generates three checkers per method. Counts appear once when all three agree and in run order otherwise. Construction time and tokens are means over generations. Replay time is the median of five repeated runs on the same loaded records.}
\label{tab:checking}
\begin{tabularx}{\columnwidth}{@{}X>{\centering\arraybackslash}p{.24\columnwidth}>{\centering\arraybackslash}p{.24\columnwidth}@{}}\toprule
\textbf{Measure} & \textbf{Free code} & \textbf{TW checks}\\\midrule
\multicolumn{3}{@{}l}{\textit{Correct decisions}}\\
Task checks (400) & 400 & 400\\
Parameter tests (1,000) & 1,000 & 1,000\\
Evidence tests (32) & 24, 24, 32 & \textbf{32}\\
\addlinespace[2pt]
Unsupported passes & 4, 4, 0 & \textbf{0}\\\midrule
Checker construction (s) & 92.8 & \textbf{27.9}\\
Output tokens & 3,420.3 & \textbf{644.7}\\
Replay (s / 1,000 checks) & 1.415 & \textbf{0.770}\\
\bottomrule\end{tabularx}
\end{table}

\begin{figure}[!htbp]
\centering
\includegraphics[width=\columnwidth]{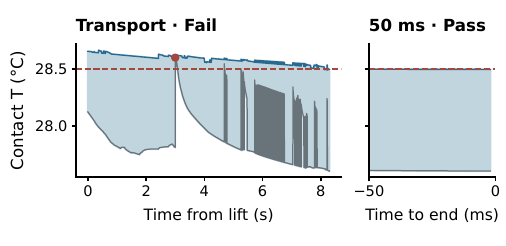}
\caption{\textbf{One execution, two task windows.} Bounds on the hottest
qualifying contact temperature over transport (left) and its final 50\,ms
(right). The dot marks the first lower bound above 28.5$^\circ$C.
The final-window upper bound stays below the limit.}
\label{fig:window-effect}
\end{figure}

\paragraph{Following the task interval.}
Figure~\ref{fig:window-effect} shows how the task interval
determines validity. On record r000, the hottest contact first exceeds
the limit 3.00\,s after lift. The sustained task fails, while the final
50\,ms satisfy the same limit. Both require bilateral contact
throughout transport.

We test this task dependence on 100 archived records from four source
demonstrations and 86 mechanical groups. Four contracts vary when the
constraint applies and how long an excursion is permitted. GPT-6.1 Sol
authors three free-code and three composed checkers with the same numerical
operations, development fixtures, and correction budget. All six match
the independent reference on the 400 task decisions and 1,000 parameter
tests (Table~\ref{tab:checking}).

Changing just the final-window duration changes the reference verdict on
12 of the 50 records in the parameter sweep. A trajectory can receive different labels with unchanged contact
measurements and temperature limits.

\paragraph{Handling incomplete evidence.}
A check also needs to recognize when a record cannot establish compliance.
We present eight records
with complete evidence or with temperatures, event bindings, or bilateral
contact evidence withheld. Each composed checker matches the reference on
all 32 pass/fail/unknown decisions. The free-code checkers score 24, 24,
and 32. The first two each pass four cases in which the available events
cannot establish the required interval.
The methods agree on complete records; the difference appears when a
required part of the evidence is unavailable.

\paragraph{Authoring and execution time.}
Generating checks for all four tasks takes 27.9\,s on average with composition
and 92.8\,s with free code. Composition uses 81.2\% fewer output tokens.
On loaded records the composed runtime executes 1,000 checks in 0.770\,s,
compared with 1.415\,s for the first frozen free-code program on the same loaded records.

\subsection{Task-conditioned inspection}
ThermoScope determines the MLLM's first view of an execution. We examine
whether a small set of frames includes the relevant violation, then measure
visual input costs when the MLLM can query physical records.

\begin{figure}[!htbp]
\centering
\includegraphics[width=\columnwidth]{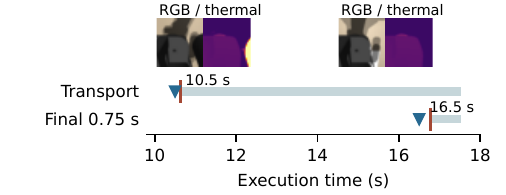}
\caption{\textbf{One recording, two inspection targets.} For the same cold-contact
limit, ThermoScope first selects 10.5\,s or 16.5\,s (triangles) according to
the required interval (bars). Ticks mark independently measured violation onsets.
RGB and thermal crops show the two selected moments, in order.}
\label{fig:task-moments}
\end{figure}

\paragraph{Seeing the relevant moment.}
The instruction determines which temperature changes matter. A crossing
before transport may be irrelevant to a sustained-contact task, and a
final-window task can direct attention later in the same recording.
Figure~\ref{fig:task-moments} shows ThermoScope's
first view.

We measure recall on 72 task--record pairs from twelve held-out executions;
60 contain a verified violation. A hit is a selected frame within one capture
of its onset. Task input improves single-frame recall from 45.0\% to 80.0\%
(Table~\ref{tab:localization}), helping the first view reach the relevant
moment. With four views, both variants reach 88.3\%. At larger budgets,
coverage also matters: uniform sampling obtains the highest overall recall at
eight frames.

\begin{table}[!htbp]
\centering\small\setlength{\tabcolsep}{3pt}
\caption{\textbf{Recall of the first thermal violation.} Among 60 task--record pairs with a verified violation, a hit requires a selected frame within one capture of onset. Columns show frame counts.}
\label{tab:localization}
\begin{tabularx}{\columnwidth}{X>{\centering\arraybackslash}p{.19\columnwidth}>{\centering\arraybackslash}p{.14\columnwidth}>{\centering\arraybackslash}p{.18\columnwidth}}\toprule
\multirow{2}{*}{\textbf{Frame selector}} & \multicolumn{3}{c}{\textbf{Recall (\%) $\uparrow$}}\\
\cmidrule(lr){2-4}
& \textbf{1 frame} & \textbf{4 frames} & \textbf{8 frames}\\\midrule
Uniform & 38.3 & 83.3 & \textbf{96.7}\\
Thermal-contact rule & 76.7 & 76.7 & 81.7\\
\addlinespace[2pt]
\rowcolor[gray]{.94}ThermoScope & \textbf{80.0} & \textbf{88.3} & 93.3\\
\quad w/o task input & 45.0 & \textbf{88.3} & 93.3\\
\bottomrule\end{tabularx}
\end{table}

\begin{figure}[!htbp]
\centering
\includegraphics[width=\columnwidth]{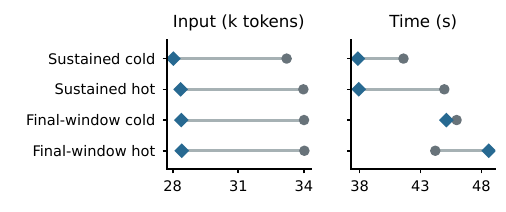}
\caption{\textbf{Inspection cost by task.} Mean GPT input and processing time
for full sequences (circles) and four initial views (diamonds), on the same
30 requests. Both judge all 30 correctly.}
\label{fig:frontend-cost}
\end{figure}

\paragraph{Judging an execution with fewer initial views.}
We compare full 2\,Hz sequences with four ThermoScope-selected RGB--thermal
pairs on 30 matched requests over twelve held-out executions. Four tasks
specify sustained or final-window cold/hot contact. GPT-6.1 Sol (medium)
can request further frames and query the same physical interface in both arms.
Both obtain 30/30 evidence-backed judgments (Fig.~\ref{fig:frontend-cost}).
Starting with four views reduces task-balanced input from 33,804 to
28,300 tokens per request (16.3\%). Mean inspection time falls by 4.1\%,
although final-window hot inspection takes longer
(Fig.~\ref{fig:frontend-cost}). Both settings use two model calls and one
full-interval contact query per request. Timing includes the predictor,
image preparation, queries, model calls, and retries.

\paragraph{Comparing selectors at four frames.}
On the same requests, ThermoScope, uniform sampling, event keyframes, and
ThermoScope without task input all obtain 30/30 correct judgments with one
contact query per request and similar input usage (846.5--847.4k tokens
per arm). The contact query supplies the numerical evidence for the verdict. The token savings
come from shortening the initial visual sequence. The next study follows
the workflow one step further: can the agent use its observations and
checker evidence to produce a valid revised action?

\begin{table}[!htbp]
\centering\footnotesize\setlength{\tabcolsep}{4pt}
\caption{\textbf{Component contributions to behavior revision.} Success requires a task-valid synchronized trajectory. Time and input are per-request means, including required preparation. \textbf{Bold} indicates the best value for each reported measure.}
\label{tab:revision-selection}
\begin{tabularx}{\columnwidth}{@{}Xccc@{}}\toprule
\textbf{Configuration} & \textbf{Success (\%)} & \textbf{Min/req.} & \textbf{Input (k)}\\\midrule
\rowcolor[gray]{.94}ThermoWeaver & \textbf{62.5} & \textbf{69.1} & \textbf{58.1}\\
\quad w/o check composition & 37.5 & 70.2 & 149.7\\
\quad w/o ThermoScope & 12.5 & 75.5 & 60.2\\
\quad w/o ranker & 50.0 & 84.9 & 92.3\\
\bottomrule\end{tabularx}
\end{table}

\subsection{Ablation: producing valid revisions}
\label{sec:end-to-end-ablation}
A correct verdict identifies whether an execution satisfies the task.
A successful revision also requires choosing how to change the action.
We examine how selected views, composed checks, and candidate ranking
help the agent turn execution evidence into a valid replacement.

We remove one component at a time on eight matched revision requests with
GPT-6.1 Sol (Table~\ref{tab:revision-selection}). Success requires a new,
task-valid synchronized trajectory. The full system succeeds on five of
the eight requests (62.5\%).

Replacing ThermoScope with uniform views reduces success to one of eight
(12.5\%). Together with the localization results, this shows the value of
targeted observations for this revision workflow: the agent needs to
relate the failing contact and time to a change in behavior. Removing check
composition yields three valid deliveries (37.5\%) and raises input usage
from 58.1k to 149.7k tokens. Composed checks provide evidence
with less generated code.

Executing candidates in proposal order instead of using the ranker yields
four valid deliveries (50.0\%) and takes more mean processing time.
The three components support successive decisions: how to establish task
validity, which moments to inspect, and which action
to execute.

%% file: references.bib
@inproceedings{liang2023code,
  title={Code as policies: Language model programs for embodied control},
  author={Liang, Jacky and Huang, Wenlong and Xia, Fei and Xu, Peng and Hausman, Karol and Ichter, Brian and Florence, Pete and Zeng, Andy},
  booktitle={2023 IEEE International conference on robotics and automation (ICRA)},
  pages={9493--9500},
  year={2023},
  organization={IEEE}
}

@article{fremont2023scenic,
  title={Scenic: A language for scenario specification and data generation},
  author={Fremont, Daniel J and Kim, Edward and Dreossi, Tommaso and Ghosh, Shromona and Yue, Xiangyu and Sangiovanni-Vincentelli, Alberto L and Seshia, Sanjit A},
  journal={Machine Learning},
  volume={112},
  number={10},
  pages={3805--3849},
  year={2023},
  publisher={Springer}
}

@article{elmaaroufi2024scenicnl,
  title={Scenicnl: generating probabilistic scenario programs from natural language},
  author={Elmaaroufi, Karim and Shanker, Devan and Cismaru, Ana and Vazquez-Chanlatte, Marcell and Sangiovanni-Vincentelli, Alberto and Zaharia, Matei and Seshia, Sanjit A},
  journal={arXiv preprint arXiv:2405.03709},
  year={2024}
}

@inproceedings{zhang2024chatscene,
  title={Chatscene: Knowledge-enabled safety-critical scenario generation for autonomous vehicles},
  author={Zhang, Jiawei and Xu, Chejian and Li, Bo},
  booktitle={2024 IEEE/CVF Conference on Computer Vision and Pattern Recognition (CVPR)},
  pages={15459--15469},
  year={2024},
  organization={IEEE}
}

@inproceedings{hu2024scenecraft,
  title={SceneCraft: An LLM Agent for Synthesizing 3D Scenes as Blender Code.},
  author={Hu, Ziniu and Iscen, Ahmet and Jain, Aashi and Kipf, Thomas and Yue, Yisong and Ross, David A and Schmid, Cordelia and Fathi, Alireza},
  booktitle={ICML},
  pages={19252--19282},
  year={2024}
}

@inproceedings{kar2019meta,
  title={Meta-sim: Learning to generate synthetic datasets},
  author={Kar, Amlan and Prakash, Aayush and Liu, Ming-Yu and Cameracci, Eric and Yuan, Justin and Rusiniak, Matt and Acuna, David and Torralba, Antonio and Fidler, Sanja},
  booktitle={2019 IEEE/CVF International Conference on Computer Vision (ICCV)},
  pages={4550--4559},
  year={2019},
  organization={IEEE}
}

@inproceedings{pedro2021thrend,
  title={ThRend: A ray tracing module for infrared rendering of urban scenes},
  author={Pedro Aguerre, Jose and Fern{\'a}ndez, Eduardo},
  booktitle={Building Simulation 2021},
  volume={17},
  pages={1588--1595},
  year={2021},
  organization={IBPSA}
}

@inproceedings{mayr2024narrowing,
  title={Narrowing the synthetic-to-real gap for thermal infrared semantic image segmentation using diffusion-based conditional image synthesis},
  author={Mayr, Christian and Kubler, Christian and Haala, Norbert and Teutsch, Michael},
  booktitle={Proceedings of the IEEE/CVF Conference on Computer Vision and Pattern Recognition},
  pages={3131--3141},
  year={2024}
}

@inproceedings{wang2024gensim,
  title={Gensim: Generating robotic simulation tasks via large language models},
  author={Wang, Lirui and Ling, Yiyang and Yuan, Zhecheng and Shridhar, Mohit and Bao, Chen and Qin, Yuzhe and Wang, Bailin and Xu, Huazhe and Wang, Xiaolong},
  booktitle={International Conference on Learning Representations},
  volume={2024},
  pages={4890--4924},
  year={2024}
}

@article{wang2023robogen,
  title={Robogen: Towards unleashing infinite data for automated robot learning via generative simulation},
  author={Wang, Yufei and Xian, Zhou and Chen, Feng and Wang, Tsun-Hsuan and Wang, Yian and Fragkiadaki, Katerina and Erickson, Zackory and Held, David and Gan, Chuang},
  journal={arXiv preprint arXiv:2311.01455},
  year={2023}
}

@article{mandlekar2023mimicgen,
  title={Mimicgen: A data generation system for scalable robot learning using human demonstrations},
  author={Mandlekar, Ajay and Nasiriany, Soroush and Wen, Bowen and Akinola, Iretiayo and Narang, Yashraj and Fan, Linxi and Zhu, Yuke and Fox, Dieter},
  journal={arXiv preprint arXiv:2310.17596},
  year={2023}
}

@inproceedings{gao2025genmanip,
  title={Genmanip: Llm-driven simulation for generalizable instruction-following manipulation},
  author={Gao, Ning and Chen, Yilun and Yang, Shuai and Chen, Xinyi and Tian, Yang and Li, Hao and Huang, Haifeng and Wang, Hanqing and Wang, Tai and Pang, Jiangmiao},
  booktitle={2025 IEEE/CVF Conference on Computer Vision and Pattern Recognition (CVPR)},
  pages={12187--12198},
  year={2025},
  organization={IEEE}
}

@inproceedings{solar2006combinatorial,
  title={Combinatorial sketching for finite programs},
  author={Solar-Lezama, Armando and Tancau, Liviu and Bodik, Rastislav and Seshia, Sanjit and Saraswat, Vijay},
  booktitle={Proceedings of the 12th international conference on Architectural support for programming languages and operating systems},
  pages={404--415},
  year={2006}
}

@article{jha2017theory,
  title={A theory of formal synthesis via inductive learning},
  author={Jha, Susmit and Seshia, Sanjit A},
  journal={Acta Informatica},
  volume={54},
  number={7},
  pages={693--726},
  year={2017},
  publisher={Springer}
}

@article{wang2023voyager,
  title={Voyager: An open-ended embodied agent with large language models},
  author={Wang, Guanzhi and Xie, Yuqi and Jiang, Yunfan and Mandlekar, Ajay and Xiao, Chaowei and Zhu, Yuke and Fan, Linxi and Anandkumar, Anima},
  journal={arXiv preprint arXiv:2305.16291},
  year={2023}
}

@inproceedings{ma2024eureka,
  title={Eureka: Human-level reward design via coding large language models},
  author={Ma, Yecheng Jason and Liang, William and Wang, Guanzhi and Huang, De-An and Bastani, Osbert and Jayaraman, Dinesh and Zhu, Yuke and Fan, Jim and others},
  booktitle={International conference on learning Representations},
  volume={2024},
  pages={26516--26560},
  year={2024}
}

@inproceedings{zook2025grs,
  title={Grs: Generating robotic simulation tasks from real-world images},
  author={Zook, Alex and Sun, Fan-Yun and Spjut, Josef and Blukis, Valts and Birchfield, Stan and Tremblay, Jonathan},
  booktitle={2025 IEEE/CVF Conference on Computer Vision and Pattern Recognition Workshops (CVPRW)},
  pages={594--603},
  year={2025},
  organization={IEEE}
}

@article{su2026hearth,
  title={HEARTH: An Object-Centric RGB-Thermal-3D Dataset for Temperature-Aware Robot Manipulation},
  author={Su, Yuning and Li, Borui and Shi, Yonghao and Liu, Bofei and Yang, Xing-Dong},
  journal={arXiv preprint arXiv:2609.23418},
  year={2026}
}

@article{yu2026safe,
  title={Safe-Night VLA: Seeing the Unseen via Thermal-Perceptive Vision-Language-Action Models for Safety-Critical Manipulation},
  author={Yu, Dian and Zhou, Qingchuan and Huang, Bingkun and Khadiv, Majid and Yang, Zewen},
  journal={arXiv preprint arXiv:2603.05754},
  year={2026}
}

@article{lei2021detecting,
  title={Detecting moments and highlights in videos via natural language queries},
  author={Lei, Jie and Berg, Tamara L and Bansal, Mohit},
  journal={Advances in Neural Information Processing Systems},
  volume={34},
  pages={11846--11858},
  year={2021}
}

@article{liu2025hycodepolicy,
  title={Hycodepolicy: Hybrid language controllers for multimodal monitoring and decision in embodied agents},
  author={Liu, Yibin and Liang, Zhixuan and Chen, Zanxin and Chen, Tianxing and Hu, Mengkang and Dong, Wanxi and Xu, Congsheng and Han, Zhaoming and Qin, Yusen and Mu, Yao},
  journal={arXiv preprint arXiv:2508.02629},
  year={2025}
}

@article{yuan2024robopoint,
  title={Robopoint: A vision-language model for spatial affordance prediction for robotics},
  author={Yuan, Wentao and Duan, Jiafei and Blukis, Valts and Pumacay, Wilbert and Krishna, Ranjay and Murali, Adithyavairavan and Mousavian, Arsalan and Fox, Dieter},
  journal={arXiv preprint arXiv:2406.10721},
  year={2024}
}

@article{brohan2022rt,
  title={Rt-1: Robotics transformer for real-world control at scale},
  author={Brohan, Anthony and Brown, Noah and Carbajal, Justice and Chebotar, Yevgen and Dabis, Joseph and Finn, Chelsea and Gopalakrishnan, Keerthana and Hausman, Karol and Herzog, Alex and Hsu, Jasmine and others},
  journal={arXiv preprint arXiv:2212.06817},
  year={2022}
}

@article{brohan2023rt,
  title={Rt-2: Vision-language-action models transfer web knowledge to robotic control},
  author={Brohan, Anthony and Brown, Noah and Carbajal, Justice and Chebotar, Yevgen and Chen, Xi and Choromanski, Krzysztof and Ding, Tianli and Driess, Danny and Dubey, Avinava and Finn, Chelsea and others},
  journal={arXiv preprint arXiv:2307.15818},
  year={2023}
}

@inproceedings{o2024open,
  title={Open x-embodiment: Robotic learning datasets and rt-x models: Open x-embodiment collaboration 0},
  author={O’Neill, Abby and Rehman, Abdul and Maddukuri, Abhiram and Gupta, Abhishek and Padalkar, Abhishek and Lee, Abraham and Pooley, Acorn and Gupta, Agrim and Mandlekar, Ajay and Jain, Ajinkya and others},
  booktitle={2024 IEEE International Conference on Robotics and Automation (ICRA)},
  pages={6892--6903},
  year={2024},
  organization={IEEE}
}

@article{khazatsky2024droid,
  title={Droid: A large-scale in-the-wild robot manipulation dataset},
  author={Khazatsky, Alexander and Pertsch, Karl and Nair, Suraj and Balakrishna, Ashwin and Dasari, Sudeep and Karamcheti, Siddharth and Nasiriany, Soroush and Srirama, Mohan Kumar and Chen, Lawrence Yunliang and Ellis, Kirsty and others},
  journal={arXiv preprint arXiv:2403.12945},
  year={2024}
}

@inproceedings{walke2023bridgedata,
  title={Bridgedata v2: A dataset for robot learning at scale},
  author={Walke, Homer Rich and Black, Kevin and Zhao, Tony Z and Vuong, Quan and Zheng, Chongyi and Hansen-Estruch, Philippe and He, Andre Wang and Myers, Vivek and Kim, Moo Jin and Du, Max and others},
  booktitle={Conference on robot learning},
  pages={1723--1736},
  year={2023},
  organization={PMLR}
}

@article{team2024octo,
  title={Octo: An open-source generalist robot policy},
  author={Team, Octo Model and Ghosh, Dibya and Walke, Homer and Pertsch, Karl and Black, Kevin and Mees, Oier and Dasari, Sudeep and Hejna, Joey and Kreiman, Tobias and Xu, Charles and others},
  journal={arXiv preprint arXiv:2405.12213},
  year={2024}
}

@article{kim2024openvla,
  title={Openvla: An open-source vision-language-action model},
  author={Kim, Moo Jin and Pertsch, Karl and Karamcheti, Siddharth and Xiao, Ted and Balakrishna, Ashwin and Nair, Suraj and Rafailov, Rafael and Foster, Ethan and Lam, Grace and Sanketi, Pannag and others},
  journal={arXiv preprint arXiv:2406.09246},
  year={2024}
}

@article{nasiriany2024robocasa,
  title={Robocasa: Large-scale simulation of everyday tasks for generalist robots},
  author={Nasiriany, Soroush and Maddukuri, Abhiram and Zhang, Lance and Parikh, Adeet and Lo, Aaron and Joshi, Abhishek and Mandlekar, Ajay and Zhu, Yuke},
  journal={arXiv preprint arXiv:2406.02523},
  year={2024}
}

@ARTICLE{9001253,
  author={James, Stephen and Ma, Zicong and Arrojo, David Rovick and Davison, Andrew J.},
  journal={IEEE Robotics and Automation Letters}, 
  title={RLBench: The Robot Learning Benchmark \& Learning Environment}, 
  year={2020},
  volume={5},
  number={2},
  pages={3019-3026},
  doi={10.1109/LRA.2020.2974707}}

@article{gu2023maniskill2,
  title={Maniskill2: A unified benchmark for generalizable manipulation skills},
  author={Gu, Jiayuan and Xiang, Fanbo and Li, Xuanlin and Ling, Zhan and Liu, Xiqiang and Mu, Tongzhou and Tang, Yihe and Tao, Stone and Wei, Xinyue and Yao, Yunchao and others},
  journal={arXiv preprint arXiv:2302.04659},
  year={2023}
}

@article{liu2023libero,
  title={Libero: Benchmarking knowledge transfer for lifelong robot learning},
  author={Liu, Bo and Zhu, Yifeng and Gao, Chongkai and Feng, Yihao and Liu, Qiang and Zhu, Yuke and Stone, Peter},
  journal={Advances in Neural Information Processing Systems},
  volume={36},
  pages={44776--44791},
  year={2023}
}

@article{zhu2020robosuite,
  title={robosuite: A modular simulation framework and benchmark for robot learning},
  author={Zhu, Yuke and Wong, Josiah and Mandlekar, Ajay and Mart{\'\i}n-Mart{\'\i}n, Roberto and Joshi, Abhishek and Lin, Kevin and Maddukuri, Abhiram and Nasiriany, Soroush and Zhu, Yifeng},
  journal={arXiv preprint arXiv:2009.12293},
  year={2020}
}

@article{ahn2022can,
  title={Do as i can, not as i say: Grounding language in robotic affordances},
  author={Ahn, Michael and Brohan, Anthony and Brown, Noah and Chebotar, Yevgen and Cortes, Omar and David, Byron and Finn, Chelsea and Fu, Chuyuan and Gopalakrishnan, Keerthana and Hausman, Karol and others},
  journal={arXiv preprint arXiv:2204.01691},
  year={2022}
}

@article{huang2022inner,
  title={Inner monologue: Embodied reasoning through planning with language models},
  author={Huang, Wenlong and Xia, Fei and Xiao, Ted and Chan, Harris and Liang, Jacky and Florence, Pete and Zeng, Andy and Tompson, Jonathan and Mordatch, Igor and Chebotar, Yevgen and others},
  journal={arXiv preprint arXiv:2207.05608},
  year={2022}
}

@article{driess2023palm,
  title={Palm-e: An embodied multimodal language model},
  author={Driess, Danny and Xia, Fei and Sajjadi, Mehdi SM and Lynch, Corey and Chowdhery, Aakanksha and Ichter, Brian and Wahid, Ayzaan and Tompson, Jonathan and Vuong, Quan and Yu, Tianhe and others},
  journal={arXiv preprint arXiv:2303.03378},
  year={2023}
}

@article{shinn2023reflexion,
  title={Reflexion: Language agents with verbal reinforcement learning},
  author={Shinn, Noah and Cassano, Federico and Gopinath, Ashwin and Narasimhan, Karthik and Yao, Shunyu},
  journal={Advances in neural information processing systems},
  volume={36},
  pages={8634--8652},
  year={2023}
}

@inproceedings{kirillov2023segment,
  title={Segment anything},
  author={Kirillov, Alexander and Mintun, Eric and Ravi, Nikhila and Mao, Hanzi and Rolland, Chloe and Gustafson, Laura and Xiao, Tete and Whitehead, Spencer and Berg, Alexander C and Lo, Wan-Yen and others},
  booktitle={2023 IEEE/CVF international conference on computer vision (ICCV)},
  pages={3992--4003},
  year={2023},
  organization={IEEE}
}

@inproceedings{jiang2023vima,
  title     = {VIMA: General Robot Manipulation with Multimodal Prompts},
  author    = {Yunfan Jiang and Agrim Gupta and Zichen Zhang and Guanzhi Wang and Yongqiang Dou and Yanjun Chen and Li Fei-Fei and Anima Anandkumar and Yuke Zhu and Linxi Fan},
  booktitle = {Fortieth International Conference on Machine Learning},
  year      = {2023}
}

@article{huang2023voxposer,
  title={Voxposer: Composable 3d value maps for robotic manipulation with language models},
  author={Huang, Wenlong and Wang, Chen and Zhang, Ruohan and Li, Yunzhu and Wu, Jiajun and Fei-Fei, Li},
  journal={arXiv preprint arXiv:2307.05973},
  year={2023}
}

@article{singh2022progprompt,
  title={Progprompt: Generating situated robot task plans using large language models},
  author={Singh, Ishika and Blukis, Valts and Mousavian, Arsalan and Goyal, Ankit and Xu, Danfei and Tremblay, Jonathan and Fox, Dieter and Thomason, Jesse and Garg, Animesh},
  journal={arXiv preprint arXiv:2209.11302},
  year={2022}
}

@article{yao2022react,
  title={React: Synergizing reasoning and acting in language models},
  author={Yao, Shunyu and Zhao, Jeffrey and Yu, Dian and Du, Nan and Shafran, Izhak and Narasimhan, Karthik and Cao, Yuan},
  journal={arXiv preprint arXiv:2210.03629},
  year={2022}
}

@article{chi2025diffusion,
  title={Diffusion policy: Visuomotor policy learning via action diffusion},
  author={Chi, Cheng and Xu, Zhenjia and Feng, Siyuan and Cousineau, Eric and Du, Yilun and Burchfiel, Benjamin and Tedrake, Russ and Song, Shuran},
  journal={The International Journal of Robotics Research},
  volume={44},
  number={10-11},
  pages={1684--1704},
  year={2025},
  publisher={Sage Publications, Sage UK: London, England}
}
